%% file: main.tex
\documentclass[11pt,a4paper]{erlarticle}

\input{preamble}
\input{distance_data}
\title{RegICL: In-Context Robot Learning with Region-Level Retrieval}
\runningtitle{RegICL}

\author[1]{Ningwei Bai}
\author[1]{Zonghao Yan}
\author[1]{Jiarui Li}
\author[1]{Liuhaichen Yang}
\author[1]{Bojun Long}
\author[1,2]{Hanbo Ma}
\author[3]{Yi Dong}
\author[1,*]{Zezhi Tang}
\affil[1]{University College London\quad
  \textsuperscript{\normalfont 2}The University of Manchester\quad
  \textsuperscript{\normalfont 3}University of Liverpool}
\titlenote{\textsuperscript{*}Corresponding author: Zezhi Tang. E-mail: zezhi.tang@ucl.ac.uk}
\date{}

\begin{document}

\maketitle

\begin{abstract}
In-context robot policies adapt to new tasks by conditioning on
retrieved demonstrations, without parameter updates. Whole-image
retrieval, however, does not indicate which object to manipulate or
where it is. We present RegICL, which adds object bounding boxes to a
retrieval-augmented vision-language-action policy in two ways: box-aware
retrieval ranks demonstrations by image and box distance, and text boxes
give the object locations in the policy input. We evaluate on held-out
tasks in LIBERO and in position-randomised scenes with duplicate
targets and similar distractors. With ground-truth boxes, RegICL raises
success over an image-only baseline from 1.9\% to 15.5\% in scenes with
seven or eight objects and from 10.0\% to 24.3\% in scenes with four.
Text boxes bring most of this gain, and box-aware retrieval helps the
policy contact the correct object first. RegICL outperforms fine-tuning
only in the more cluttered scenes, and boxes do not improve success in
fixed layouts.
\end{abstract}


\begin{figure}[H]
\centering
\includegraphics[width=0.95\linewidth]{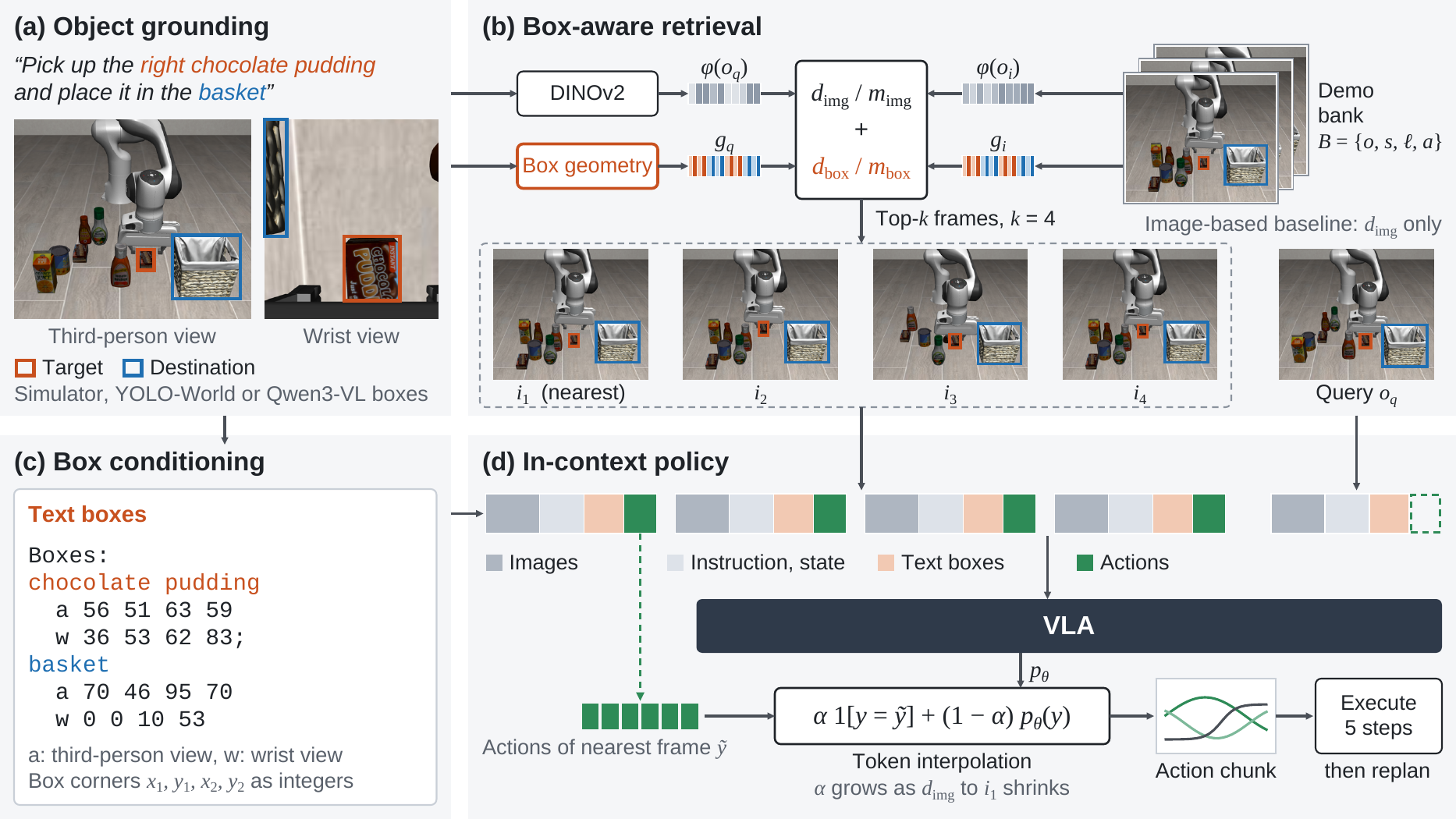}
\caption{Overview of RegICL. (a) The target and destination are
localised in both camera views. (b) Box-aware retrieval ranks
demonstration frames by the sum of normalised image and box distances.
(c) Boxes enter the policy as text.
(d) The VLA model predicts action tokens from the retrieved frames and
the query, which are interpolated with the actions of the nearest
frame.}
\label{fig:pipeline}
\end{figure}

\section{Introduction}

Vision-language-action (VLA) models map visual observations and
language instructions to robot
actions~\cite{zitkovich2023rt2,kim2024openvla,black2024pi0,pertsch2025fast}.
Adapting them to a new task usually requires fine-tuning. Existing
post-training methods for robot policies either update the policy
weights~\cite{lu2025vlarl,yang2026wamopd} or keep them frozen and
compensate with an additional learned model~\cite{yang2026gaf,sheng2026corrector}. In-context
robot learning instead conditions the policy on demonstrations at
inference time and keeps its parameters
fixed~\cite{dipalo2024kat,fu2025icrt}, following in-context learning in
language models~\cite{brown2020gpt3}. Retrieval-based methods such as
RICL~\cite{sridhar2025ricl} select the demonstration frames most
similar to the current observation as context.

This setting requires the policy to identify and locate the target in
both the demonstrations and the current scene, which is difficult when
layouts vary or similar objects are present. VLA models with high
success on LIBERO~\cite{liu2023libero} degrade sharply under
perturbations~\cite{zhou2025liberopro,fei2025liberoplus} and may repeat
a learned grasp after the target has been
replaced~\cite{zhou2025liberopro}. Retrieval by whole-image similarity
carries a related risk: a retrieved frame may resemble the current
scene while showing the target in a different place.

Object regions provide this missing information. In robot learning,
they have been used to structure policy inputs~\cite{zhu2022viola} and as
intermediate reasoning steps~\cite{zawalski2024ecot}. Marks on the image
have also served as visual prompts~\cite{fang2024moka}. Retrieval has mainly served to select
training data~\cite{du2023behavior,memmel2025strap}, and RICL ranks
frames by image-level features. In document understanding, retrieving
regions instead of pages reduces irrelevant
context~\cite{li2026regionrag}. Whether object regions also benefit an
in-context policy, through retrieval, conditioning, or both, remains
unclear.

We propose RegICL, which extends RICL~\cite{sridhar2025ricl} and
$\pi_0$-FAST~\cite{pertsch2025fast} with object bounding boxes. Boxes
are used first to retrieve demonstration frames and then to condition
the policy on the object locations in the retrieved and current
frames. They are obtained from the simulator or from a fine-tuned
detector. The contributions are as follows:

\begin{itemize}
    \item We propose a box-aware retrieval method that combines image
    and box distances and requires no retraining of the policy.

    \item We integrate object boxes into an in-context VLA policy and
    compare text boxes with learned box tokens.

    \item We construct position-randomised LIBERO-Object variants with
    changing layouts, duplicate targets, and similar distractors.

    \item We separate the effects of retrieval and conditioning, and
    analyse box sources and manipulation stages on held-out tasks.
\end{itemize}

\section{Method}

\Cref{fig:pipeline} gives an overview of RegICL. The example shows a
scene with duplicate targets, ground-truth boxes, and frames selected
by box-aware retrieval. Images are cropped for display.

\subsection{Object Grounding}
Given an image and the names of the target and the destination, the
open-vocabulary detector YOLO-World~\cite{cheng2024yoloworld} predicts
one box per object in the third-person and wrist views. We fine-tune
it on LIBERO-90 frames with boxes derived from simulator segmentation.
The most confident detection above a threshold of 0.05 is kept;
otherwise, the box is treated as missing. For duplicate targets, the
instance is chosen among the most confident candidates by the left or
right relation in the instruction. The relation is reversed in the
wrist view, whose camera is rotated by 180 degrees.

\subsection{Box-Aware Retrieval}
\label{sec:retrieval}

For each task, the retrieval bank
$\mathcal{B}=\{(o_i, s_i, \ell_i, a_i)\}_{i=1}^{N}$ contains every
frame of its demonstrations, where $o_i$ denotes the third-person and
wrist images, $s_i$ the proprioceptive state, $\ell_i$ the
instruction, and $a_i$ the action chunk starting at frame $i$. At each
planning step, $k=4$ frames are retrieved for the current observation
$o_q$.

\subsubsection{Image Distance}

The third-person image is resized to $224 \times 224$ and encoded
with DINOv2 ViT-B/14~\cite{oquab2023dinov2}, as
in~\cite{sridhar2025ricl}. The $16 \times 16$ patch features are
averaged over $2 \times 2$ groups and concatenated into an embedding
$\phi(o) \in \mathbb{R}^{D}$ with $D = 64 \cdot 768$, which preserves a
coarse spatial layout. The image distance is
\begin{equation}
    d_{\mathrm{img}}(q, i) =
    \left\lVert \phi(o_q) - \phi(o_i) \right\rVert_2 .
    \label{eq:img-distance}
\end{equation}

\subsubsection{Box Distance}

Image features describe the whole scene but not which objects are
relevant to the task. For object
$j \in \{\text{target}, \text{destination}\}$ in camera view $v$, we
therefore define
\begin{equation}
    g_{v,j} =
    \begin{cases}
        (c_x, c_y, w, h), & \text{if object } j
        \text{ is visible in view } v, \\
        (-1, -1, -1, -1), & \text{otherwise},
    \end{cases}
    \label{eq:box-geometry}
\end{equation}
where $(c_x, c_y, w, h)$ are the normalised centre, width, and height
of its box. Concatenation over both objects and views gives
$g \in \mathbb{R}^{16}$, and the box distance is
$d_{\mathrm{box}}(q, i) = \lVert g_q - g_i \rVert_2$.

\subsubsection{Combined Ranking}

Each distance is normalised by its median $m$ over pairs of frames in
the bank:
\begin{equation}
    d(q, i) =
    \frac{d_{\mathrm{img}}(q, i)}{m_{\mathrm{img}}} +
    \frac{d_{\mathrm{box}}(q, i)}{m_{\mathrm{box}}} .
    \label{eq:box-aware}
\end{equation}
The $k$ frames with the smallest distances are retrieved in ascending
order:
\begin{equation}
    (i_1, \dots, i_k) =
    \operatorname*{TopK}_{i \in \{1,\dots,N\}}
    \bigl(-d(q, i)\bigr) .
    \label{eq:topk}
\end{equation}
Box-aware retrieval is applied at evaluation time and requires no
retraining. The training contexts are retrieved from the other
demonstrations of the same task by image distance. As a baseline, we
use image-based retrieval, which replaces $d$ with $d_{\mathrm{img}}$
in \cref{eq:topk}. Appendix~\ref{app:retrieval} compares both methods for
one query.

\subsection{In-Context Policy}
\label{sec:policy}

The policy uses $\pi_0$-FAST~\cite{black2024pi0,pertsch2025fast} as
the VLA backbone. Its input consists of $k$ demonstration blocks and a
query block. Each demonstration block contains the images, state,
instruction, and action chunk of a retrieved frame; the query block
contains the current images, state, and instruction. Action chunks are
represented as discrete FAST tokens, and the tokens
$y_1, \dots, y_T$ of the current chunk are generated autoregressively.

The predicted distribution is interpolated with the action of the
nearest retrieved frame $i_1$~\cite{sridhar2025ricl}. Let
$p_\theta(y_t \mid y_{<t}, \mathcal{C})$ be the network prediction
given the context $\mathcal{C}$, and let $\tilde{y}_t$ be the $t$-th
action token of frame $i_1$. The final distribution is
\begin{equation}
    p(y_t \mid y_{<t}, \mathcal{C}) =
    \alpha\, \mathbf{1}\!\left[y_t = \tilde{y}_t\right] +
    (1 - \alpha)\, p_\theta(y_t \mid y_{<t}, \mathcal{C}) ,
    \label{eq:interpolation}
\end{equation}
where $\mathbf{1}[\cdot]$ is the indicator function and
\begin{equation}
    \alpha = \exp\!\left(-\lambda\,
    \frac{\min\left(d_{\mathrm{img}}(q, i_1),\, d_{\max}\right)}
    {d_{\max}}\right), \qquad \lambda = 10 .
    \label{eq:alpha}
\end{equation}
Here, $d_{\max}$ is the largest embedding distance among the retrieved
groups in the training data. The policy thus tends to copy the action
tokens of a closely matching frame and relies on the network as the
distance grows. The weight depends on the image distance for both
retrieval methods. Training minimises the cross-entropy of the
interpolated distribution,
\begin{equation}
    \mathcal{L}(\theta) = -\frac{1}{T} \sum_{t=1}^{T}
    \log p(y_t^{*} \mid y_{<t}^{*}, \mathcal{C}) ,
    \label{eq:loss}
\end{equation}
where $y_t^{*}$ are the tokens of the demonstrated action chunk.

\subsection{Box Conditioning}

Every block, both the retrieved demonstrations and the query, receives the
boxes of the target and the destination in both camera views. RegICL writes
them into the prompt as text: the name of each object is followed by the
corners of its boxes, rounded to integers from 0 to 99. This adds no
parameters, and the policy can relate the position of the target in the
query to its position in each demonstration. As an alternative, we encode
each box as one learned token.

During training, the boxes are perturbed with errors similar to those of a
detector. At evaluation time, demonstration boxes come from the simulator,
and query boxes from the simulator or a detector.
Appendix~\ref{app:boxes} gives the prompt, the token encoder, and the noise
settings.

\section{Experimental Setup}
\subsection{Datasets}
\subsubsection{LIBERO Benchmarks}
LIBERO-90 and LIBERO-Object~\cite{liu2023libero} contain 90 and ten
manipulation tasks, respectively, with 50 demonstrations per task. We
evaluate on ten held-out LIBERO-90 tasks, with policies trained on the
other 80, and on five held-out LIBERO-Object tasks, with policies trained
on LIBERO-90 and the other five.

\subsubsection{Position-Randomised LIBERO-Object}
We construct three variants of LIBERO-Object (Appendix~\ref{app:scenes}). In
\textit{rand}, movable objects are placed at random positions. In
\textit{dup}, an identical copy of the target is added, and the
instruction specifies the left or right instance. In \textit{similar},
a visually similar distractor is added. The scenes contain seven or
eight objects; a four-object version of each variant is also
generated.

A scripted expert generates 200 successful demonstrations per task and
variant, yielding 6,000 episodes for each object count. The policies are trained on all
4,500 LIBERO-90 episodes and 3,000 randomised episodes covering five
target objects, and are evaluated on the remaining five. All variants
of a target belong to the same split. Except for the bbq sauce, the
held-out objects are also targets of LIBERO-90 tasks in other scenes.
``Held-out'' therefore means that no randomised training episode has the
object as its target.

\subsection{Baselines and Evaluation}
We evaluate RegICL against two baselines: an image-only retrieval
baseline using visual distance without bounding boxes, and direct
fine-tuning using neither demonstrations nor boxes. Unless stated
otherwise, all policies for the randomised scenes are initialised from
the same $\pi_0$-FAST checkpoint and trained for 30k steps with a batch
size of 8.

At test time, retrieval policies query a bank of 20 demonstrations per
task. We run 20 trials per task and variant and
750 trials for the 7-to-8-object retrieval comparison. Throughout the
tables, bracketed values report 95\% Wilson confidence intervals, and
paired comparisons on identical initial states are assessed via an
exact McNemar test~\cite{mcnemar1947}.

\section{Experimental Results}
\label{sec:results}

We compare RegICL with the baselines, separate the two uses of boxes, and
then replace ground-truth boxes with detector predictions. Appendix~\ref{app:more}
gives the full results.

\subsection{RegICL improves in-context control in randomised scenes}

RegICL raises success over the image-only baseline from 1.9\% to 15.5\%
with seven or eight objects and from 10.0\% to 24.3\% with four
($p < 0.001$ for both; \cref{tab:main}). It also outperforms fine-tuning
in the more cluttered scenes (14.7\% against 5.3\%, $p < 0.001$) and is on
par with it in the simpler ones ($p = 0.53$). The image-only baseline
falls below fine-tuning in both, so demonstrations alone are not enough.
With the roles of the training and held-out objects swapped (second
split), RegICL again outperforms the image-only baseline and fine-tuning
(29.7\% against 4.3\% and 7.0\%, $p < 0.001$ for both).
Only the in-context policies were trained with the instruction removed
from half of the samples, which may also affect this comparison.

\begin{table}[!htb]
\tablestyle
\caption{\textbf{RegICL improves on the image-only baseline in every variant.} Success rate (\%) in randomised scenes with ground-truth boxes. Each variant has 100 trials. Brackets give 95\% confidence intervals.}
\label{tab:main}
\begin{tabular*}{\linewidth}{@{\extracolsep{\fill}}lccccc@{}}
\toprule
 & & \multicolumn{2}{c}{Image-based retrieval} & \multicolumn{2}{c}{Box-aware retrieval} \\
\cmidrule(lr){3-4}\cmidrule(l){5-6}
Variant & Fine-tuning & No box & Text boxes & No box & Text boxes (RegICL) \\
\midrule
\tabgroup{6}{Seven or eight objects} \\
rand & 4.0 & 1.0 & \textbf{11.0} & 2.0 & 10.0 \\
dup & 6.0 & 3.0 & 12.0 & 5.0 & \textbf{18.0} \\
similar & 6.0 & 2.0 & \textbf{19.0} & 5.0 & 16.0 \\
All (300 trials) & 5.3 \ci{3.3, 8.5} & 2.0 \ci{0.9, 4.3} & 14.0 \ci{10.5, 18.4} & 4.0 \ci{2.3, 6.9} & \textbf{14.7} \ci{11.1, 19.1} \\
All (750 trials) & -- & 1.9 \ci{1.1, 3.1} & \textbf{15.5} \ci{13.1, 18.2} & 4.9 \ci{3.6, 6.7} & \textbf{15.5} \ci{13.1, 18.2} \\
Second split (300 trials) & 7.0 \ci{4.6, 10.5} & 4.3 \ci{2.5, 7.3} & 26.7 \ci{22.0, 31.9} & 4.7 \ci{2.8, 7.7} & \textbf{29.7} \ci{24.8, 35.1} \\
\midrule
\tabgroup{6}{Four objects} \\
rand & \textbf{27.0} & 11.0 & 22.0 & 21.0 & \textbf{27.0} \\
dup & 20.0 & 12.0 & 18.0 & 16.0 & \textbf{25.0} \\
similar & 20.0 & 7.0 & 20.0 & 15.0 & \textbf{21.0} \\
All (300 trials) & 22.3 \ci{18.0, 27.4} & 10.0 \ci{7.1, 13.9} & 20.0 \ci{15.9, 24.9} & 17.3 \ci{13.5, 22.0} & \textbf{24.3} \ci{19.8, 29.5} \\
\bottomrule
\end{tabular*}
\end{table}

\subsection{Boxes help find the target, and grasping limits success}

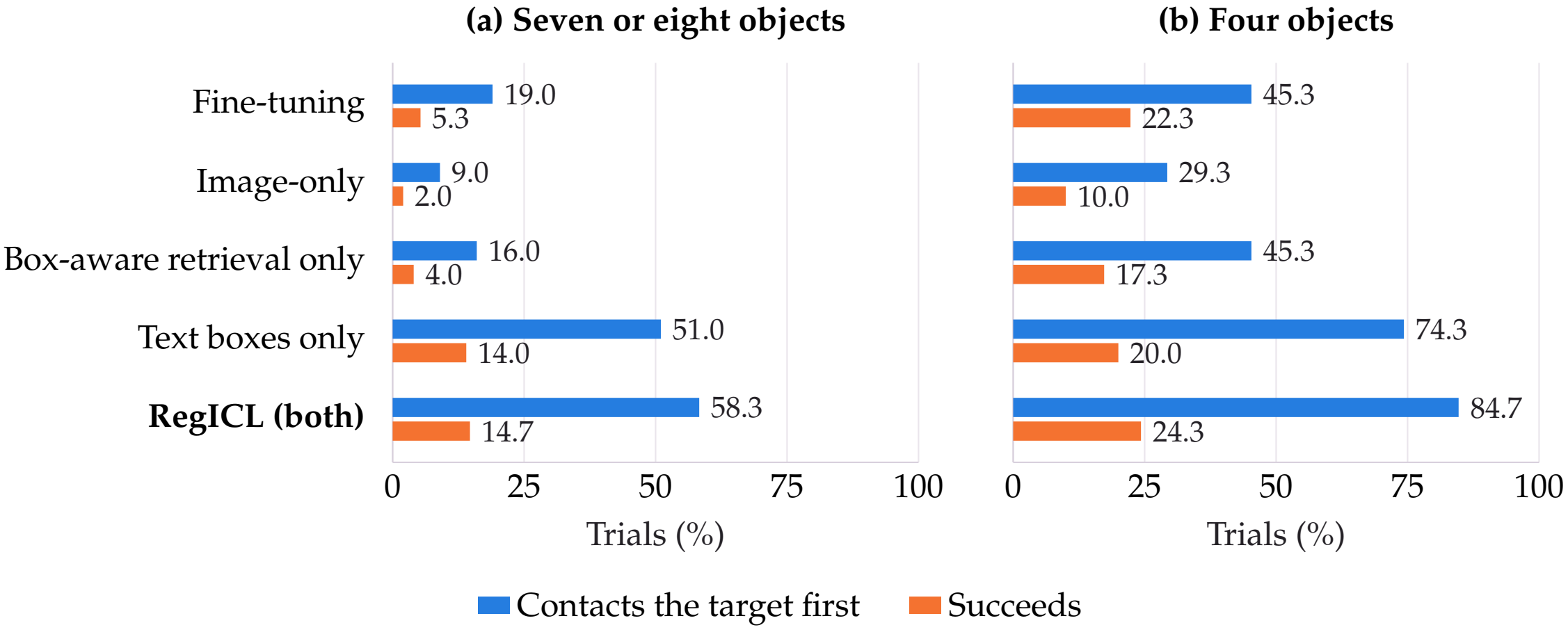
\begin{figure}[!htb]
\centering\footnotesize
\begin{tikzpicture}
\pgfplotsset{
  bars/.style={
    scale only axis, height=38mm, xbar=1.2pt, bar width=5.2pt,
    y dir=reverse, ytick={1,...,5}, ymin=0.45, ymax=5.55, xmin=0, xmax=100,
    xtick={0,25,50,75,100}, xlabel={Trials (\%)},
    axis x line*=bottom, axis y line*=left, tick style={draw=none},
    axis line style={ERLRule}, xmajorgrids, grid style={ERLRule!55},
    title style={font=\footnotesize\bfseries, yshift=-1mm},
    nodes near coords, every node near coord/.append style={font=\scriptsize,
      text=ERLText, /pgf/number format/.cd, fixed, fixed zerofill, precision=1}},
  every axis label/.append style={text=ERLText}}
\begin{axis}[bars, name=a, width=50mm, title={(a) Seven or eight objects},
  yticklabels={Fine-tuning, Image-only, Box-aware retrieval only, Text boxes only, \textbf{RegICL (both)}},
  legend to name=barlegend, reverse legend, legend columns=2,
  legend style={draw=none, font=\footnotesize, /tikz/every even column/.append style={column sep=4mm}},
  legend image code/.code={\fill[#1] (0,-0.7mm) rectangle (3mm,0.9mm);}]
\addplot[fill=chartorange, draw=none] coordinates {(5.3,1) (2.0,2) (4.0,3) (14.0,4) (14.7,5)};
\addplot[fill=chartblue, draw=none] coordinates {(19.0,1) (9.0,2) (16.0,3) (51.0,4) (58.3,5)};
\legend{Succeeds, Contacts the target first}
\end{axis}
\begin{axis}[bars, name=b, at={(a.south east)}, xshift=9mm, width=50mm,
  title={(b) Four objects}, yticklabels={}]
\addplot[fill=chartorange, draw=none] coordinates {(22.3,1) (10.0,2) (17.3,3) (20.0,4) (24.3,5)};
\addplot[fill=chartblue, draw=none] coordinates {(45.3,1) (29.3,2) (45.3,3) (74.3,4) (84.7,5)};
\end{axis}
\end{tikzpicture}\\[1mm]
\pgfplotslegendfromname{barlegend}
\caption{\textbf{Boxes help the policy find the target, and grasping remains the bottleneck.}
Share of trials in which the policy contacts the target first and in which
it succeeds, with ground-truth boxes and 300 trials per policy.}
\label{fig:results}
\end{figure}

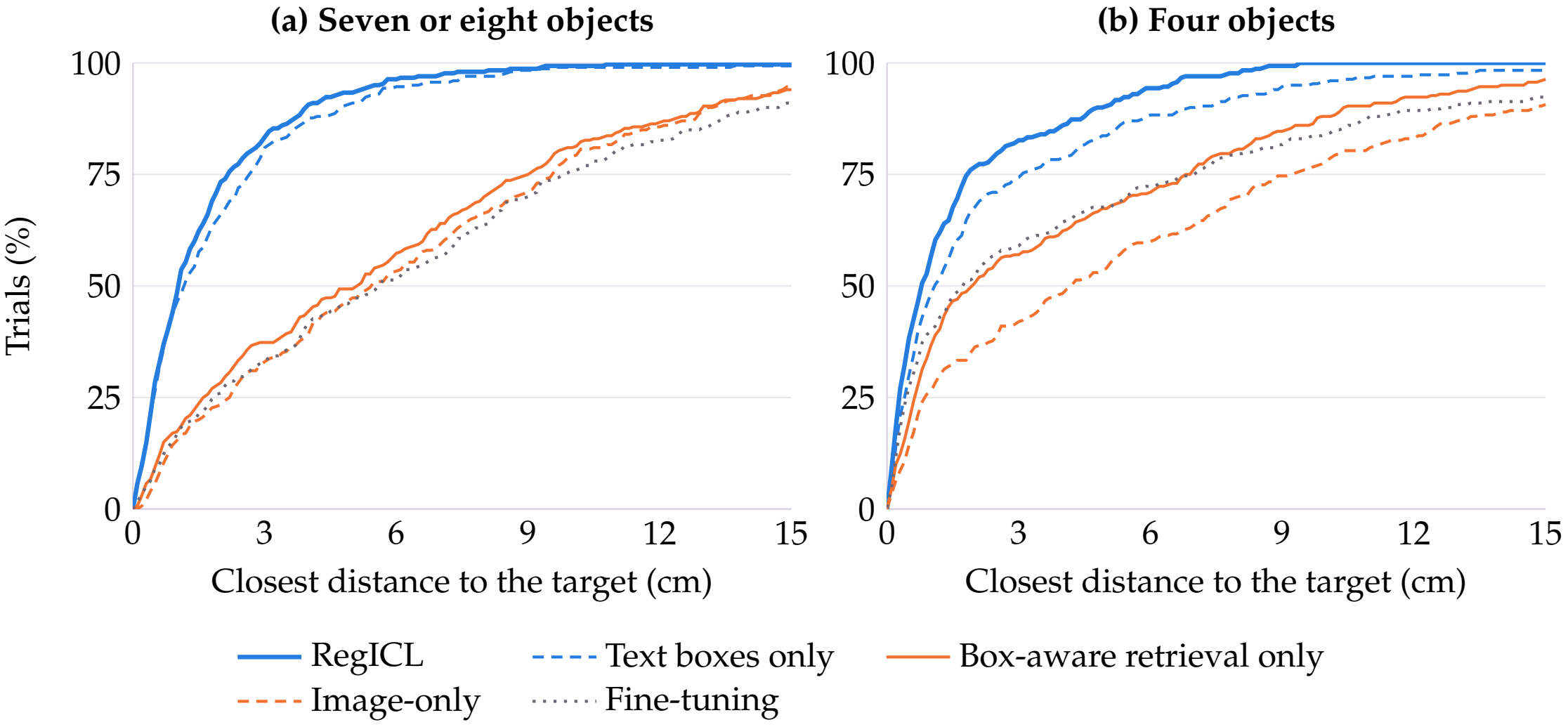
\begin{figure}[!htb]
\centering\footnotesize
\begin{tikzpicture}
\pgfplotsset{reach/.style={scale only axis, height=42mm, width=62mm, xmin=0, xmax=15, ymin=0, ymax=100,
    xtick={0,3,...,15}, ytick={0,25,...,100}, xlabel={Closest distance to the target (cm)},
    axis x line*=bottom, axis y line*=left, tick style={draw=none},
    axis line style={ERLRule}, ymajorgrids, grid style={ERLRule!55},
    title style={font=\footnotesize\bfseries, yshift=-1mm}}}
\begin{axis}[reach, name=a, title={(a) Seven or eight objects}, ylabel={Trials (\%)}, ylabel shift=3pt,
  legend to name=reachlegend, legend columns=3, legend cell align=left,
  legend style={draw=none, font=\footnotesize, /tikz/every even column/.append style={column sep=4mm}}]
\addplot[chartblue, very thick] table[x=cm, y=regicl] {\distanceseven};
\addplot[chartblue, thick, densely dashed] table[x=cm, y=text] {\distanceseven};
\addplot[chartorange, thick] table[x=cm, y=boxretrieval] {\distanceseven};
\addplot[chartorange, thick, densely dashed] table[x=cm, y=image] {\distanceseven};
\addplot[ERLMuted, thick, dotted] table[x=cm, y=finetune] {\distanceseven};
\legend{RegICL, Text boxes only, Box-aware retrieval only, Image-only, Fine-tuning}
\end{axis}
\begin{axis}[reach, at={(a.south east)}, xshift=9mm, title={(b) Four objects}]
\addplot[chartblue, very thick] table[x=cm, y=regicl] {\distancefour};
\addplot[chartblue, thick, densely dashed] table[x=cm, y=text] {\distancefour};
\addplot[chartorange, thick] table[x=cm, y=boxretrieval] {\distancefour};
\addplot[chartorange, thick, densely dashed] table[x=cm, y=image] {\distancefour};
\addplot[ERLMuted, thick, dotted] table[x=cm, y=finetune] {\distancefour};
\end{axis}
\end{tikzpicture}\\[1mm]
\pgfplotslegendfromname{reachlegend}
\caption{\textbf{With text boxes, the gripper gets closer to the target.}
Share of trials in which the gripper came within a given horizontal distance
of the target at any time, with ground-truth boxes and 300 trials per policy.}
\label{fig:reach}
\end{figure}

With seven or eight objects, RegICL contacts the target first in 58\% of
trials, compared with 9\% for the image-only baseline
(\cref{fig:results}). Its median closest distance to the target is
1.0\,cm, against 5.5\,cm (\cref{fig:reach}). Still, the target is the
first object it lifts in only 29\%. Three quarters of
its successes come from the two box-shaped objects, and few from the
three bottles.

\subsection{Text boxes drive success, and retrieval improves selection}

Text boxes bring most of the gain in success. Box-aware retrieval helps
the policy without boxes (1.9\% to 4.9\%, $p < 0.001$). Once text boxes
are given, it still makes the policy contact the target first more often
(53.7\% to 59.5\%, $p < 0.001$), but success stays at 15.5\%. Its effect on
success is largest early in training: 3.3\% to 8.0\% after 10k steps
($p = 0.004$; \cref{tab:steps}).

The same coordinates do not help as learned box tokens (2.7\%, $p = 0.69$
against no boxes). Text boxes may work better because they reuse number and
word embeddings that the backbone already knows.

\subsection{Detector boxes keep much of the gain}

With YOLO-World trained only on LIBERO-90, success is 9.3\% with seven or
eight objects, compared with 2.0\% without boxes and 14.0\% with ground
truth (\cref{tab:detectors}). Random or missing boxes give no gain, so the
policy uses the position in the box and not just the extra text.
Qwen3-VL~\cite{bai2025qwen3vl}, fine-tuned on the same data, guides the policy to the target less often than YOLO-World
($p < 0.001$). It returns a box for almost every query, while YOLO-World
skips uncertain objects and is more accurate when it answers
(Appendix~\ref{app:detectors}). When detector boxes also rank the
demonstrations, success is 11.0\% with YOLO-World but only 5.3\% with
Qwen3-VL (\cref{tab:retrieval}).

\begin{table}[!htb]
\tablestyle
\caption{\textbf{Detector boxes keep much of the gain.} Success and first
contact with the target (\% of 300 trials) for the text-box policy with
image-based retrieval. $^\dagger$Detector also trained on
LIBERO-Object scenes with labels of the held-out objects.}
\label{tab:detectors}
\begin{tabular*}{\linewidth}{@{\extracolsep{\fill}}lcccc@{}}
\toprule
 & \multicolumn{2}{c}{7--8 objects} & \multicolumn{2}{c}{4 objects} \\
\cmidrule(lr){2-3}\cmidrule(l){4-5}
Query boxes & Target first & Success & Target first & Success \\
\midrule
Ground truth & 51.0 & 14.0 & 74.3 & 20.0 \\
YOLO-World & 36.3 & 9.3 & 56.0 & 17.3 \\
Qwen3-VL & 23.3 & 6.3 & 47.0 & 16.0 \\
YOLO-World$^\dagger$ & 46.3 & 12.7 & 69.3 & 20.3 \\
Qwen3-VL$^\dagger$ & 31.3 & 11.7 & 57.3 & 16.0 \\
\midrule
Missing & 12.7 & 2.7 & 28.0 & 7.0 \\
Random & 10.7 & 1.3 & 30.7 & 8.3 \\
No-box policy & 9.0 & 2.0 & 29.3 & 10.0 \\
\bottomrule
\end{tabular*}
\end{table}

\subsection{Boxes matter when positions change}

The text-box policy trained with seven or eight objects transfers to
scenes with four (21.0\%). The image-only baseline is not weak in itself:
trained and tested in the fixed layouts of LIBERO-Object, it reaches 62.8\%
on the same five held-out objects (\cref{tab:fixed}), against 1.9\% in the
randomised scenes. In fixed layouts, boxes do not improve success, and
text boxes lower it (27.5\% to 15.5\% on LIBERO-90, $p < 0.001$; 62.8\% to
55.2\% on LIBERO-Object, $p = 0.042$). The policy can probably infer
the target location from the layout there.

\FloatBarrier

\section{Conclusion}
\label{sec:conclusion}

RegICL uses object boxes both to retrieve demonstrations and to condition
an in-context robot policy. In position-randomised scenes with
ground-truth boxes, it raises success over an image-only baseline from
1.9\% to 15.5\% with seven or eight objects and from 10.0\% to 24.3\% with
four. Boxes mainly help the policy find the target, and grasping remains
the bottleneck. Boxes from a detector trained only on LIBERO-90 keep
much of the gain.

The randomised results are limited to simulation, one backbone, and one
training seed, and boxes do not help in fixed layouts. The comparison with
fine-tuning does not separate the effect of the demonstrations from that of
instruction removal during training. Future work will address retrieval that tolerates inaccurate boxes, further backbones and seeds,
and real robots.

\bibliographystyle{plainnat}
\bibliography{references}

\clearpage
\appendix
\section{Scene Examples}
\label{app:scenes}

\begin{figure}[H]
\centering
\setlength{\tabcolsep}{2pt}
\begin{tabular}{cccc}
 & \textit{rand} & \textit{dup} & \textit{similar} \\
\rotatebox{90}{\makebox[0.31\linewidth][c]{7--8 objects}} &
\includegraphics[width=0.31\linewidth]{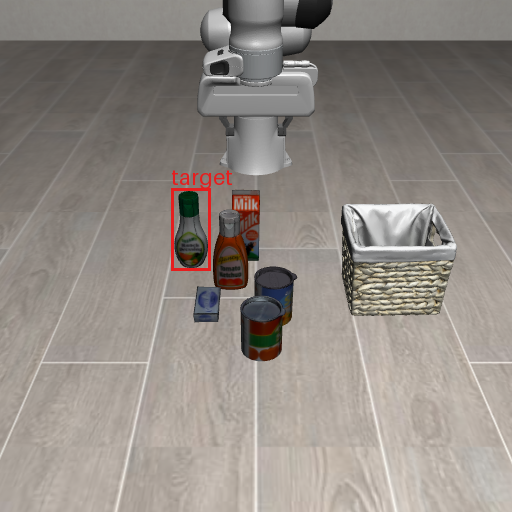} &
\includegraphics[width=0.31\linewidth]{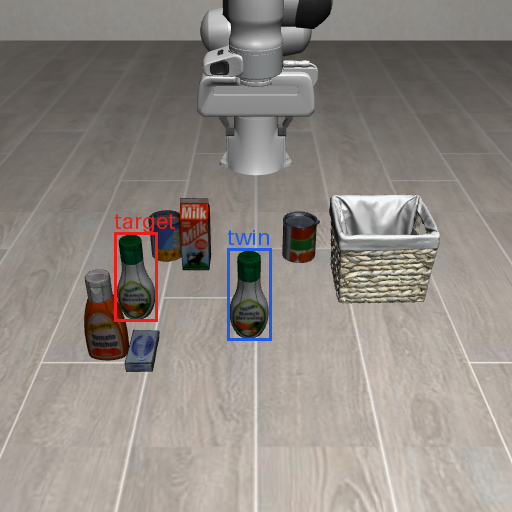} &
\includegraphics[width=0.31\linewidth]{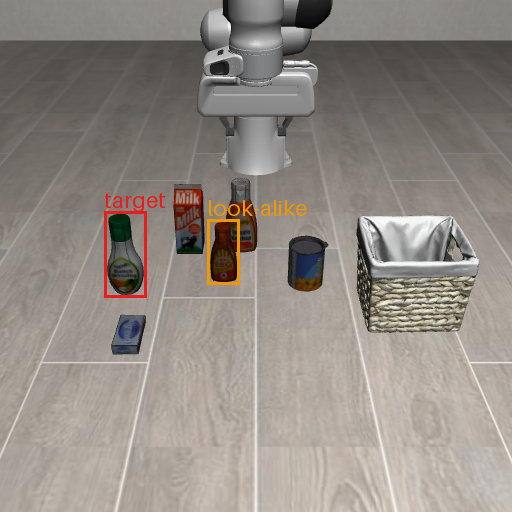} \\
\rotatebox{90}{\makebox[0.31\linewidth][c]{4 objects}} &
\includegraphics[width=0.31\linewidth]{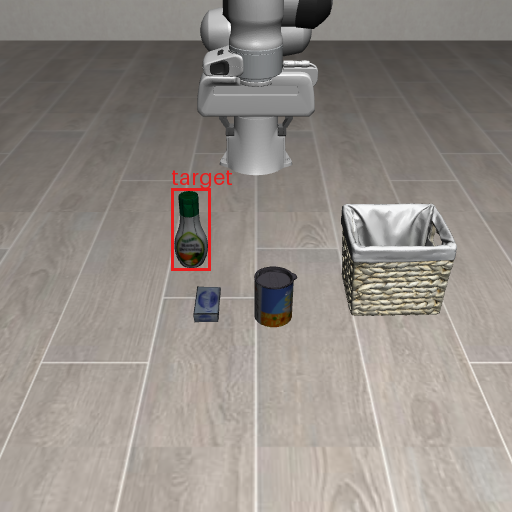} &
\includegraphics[width=0.31\linewidth]{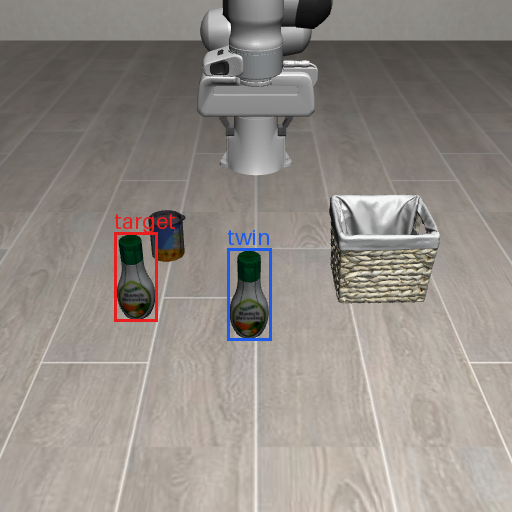} &
\includegraphics[width=0.31\linewidth]{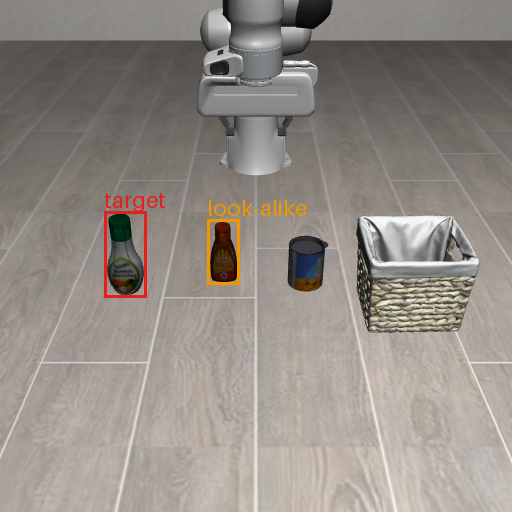} \\
\end{tabular}
\caption{Third-person views of the position-randomised LIBERO-Object
variants for the task ``pick up the salad dressing and place it in
the basket''. Counts include the basket. In \textit{dup}, the
instruction asks for the left salad dressing, and an identical copy
is placed in the scene. In \textit{similar}, a bbq sauce bottle is
added as a visually similar distractor. The marks show the target
(red), its identical copy (blue), and the similar distractor (orange)
for illustration only; they are not policy inputs.}
\label{fig:scenes}
\end{figure}

\Cref{fig:scenes} shows the three position-randomised variants for
the salad-dressing task from the same initial-state index. The upper
row shows the scenes with seven or eight objects used in the main
experiments, and the lower row shows the four-object versions. Both
counts include the basket.

\clearpage
\section{Box Conditioning Details}
\label{app:boxes}

\textbf{Prompt.} The text of each block contains the instruction, the
state, and the boxes:
\begin{quote}
\small\ttfamily\raggedright
Task: <instruction>, State: <state>; Boxes: chocolate pudding a 51 44 56 50
w 38 50 62 83; basket a 66 43 89 66 w 0 0 14 3;
\end{quote}
Here, \texttt{a} marks the third-person view and \texttt{w} the wrist view.
The four numbers are the corners $(x_1, y_1, x_2, y_2)$, normalised by the
image size and scaled to 0--99. An object that is not visible in a view is
written as \texttt{none}. In demonstration blocks, the text is followed by
the action tokens.

\textbf{Box tokens.} Each box $b \in [0,1]^4$ of object $j$ in view $v$
becomes one continuous token,
\begin{equation}
    z_{v,j} = \mathrm{MLP}\bigl(\gamma(b)\bigr) + e_v + e_j ,
    \label{eq:box-token}
\end{equation}
where $\gamma$ concatenates the coordinates with their Fourier
features~\cite{tancik2020fourier} at eight frequencies, and $e_v$ and
$e_j$ are learned embeddings of the view and the object. For a missing
box, a learned embedding replaces the MLP output. The tokens are placed
between the image and text tokens of the block. The output layer and all
embeddings start at zero, so that training starts close to the pretrained
policy.

\textbf{Box noise.} The noise follows the errors of YOLO-World on held-out
LIBERO-90 tasks. Centres and sizes are jittered by a few per cent, 3\% of
the boxes are replaced by random ones, and 5\% are dropped. In addition,
10\% of the blocks receive no boxes at all. The LIBERO-90 policies use
stronger noise, fitted to Qwen3-VL~\cite{bai2025qwen3vl}.

\clearpage
\section{Retrieval Example}
\label{app:retrieval}

\begin{figure}[H]
\centering
\includegraphics[width=\linewidth]{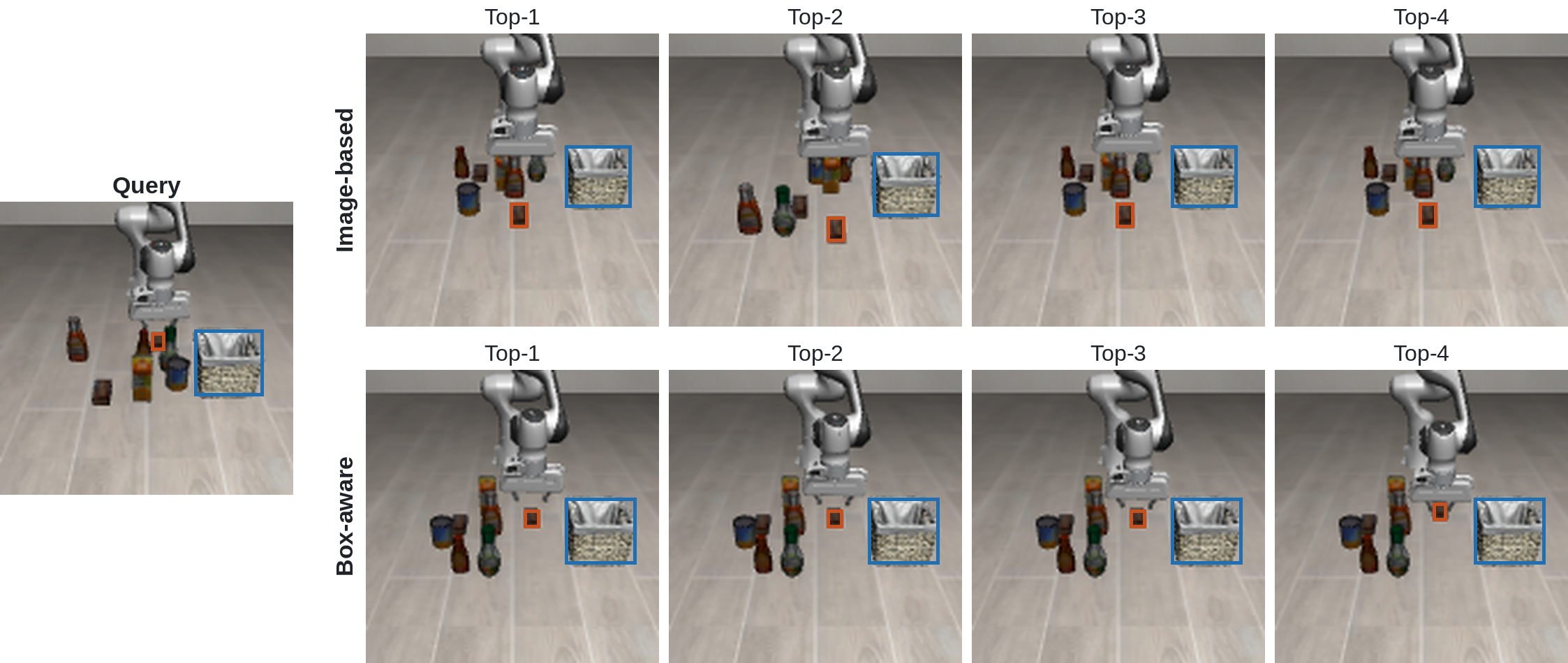}
\caption{Frames retrieved by image-based and box-aware retrieval for
the same query, in ascending order of distance. Only the third-person
view is shown. Boxes mark the target (orange) and the basket (blue).}
\label{fig:retrieval}
\end{figure}

\Cref{fig:retrieval} compares the two retrieval methods for one query
frame of a \textit{dup} scene with a held-out target. The instruction
asks for the right chocolate pudding. The query is taken from a
demonstration outside the retrieval bank and was chosen to show a case
in which the methods differ. In the frames selected by image-based
retrieval, the target is far from its position in the query, whereas
box-aware retrieval selects frames in which it is close.

\Cref{tab:boxtext} lists the box coordinates of each block, which the policy
receives in the text format of Appendix~\ref{app:boxes}.

\begin{table}[H]
\tablestyle
\caption{Box coordinates $(x_1, y_1, x_2, y_2)$ of the blocks in
\cref{fig:retrieval}, scaled to 0--99.}
\label{tab:boxtext}
\begin{tabular*}{\linewidth}{@{\extracolsep{\fill}}llcccc@{}}
\toprule
 & & \multicolumn{2}{c}{Target (chocolate pudding)}
 & \multicolumn{2}{c}{Destination (basket)} \\
\cmidrule(lr){3-4}\cmidrule(lr){5-6}
Retrieval & Block & Third-person & Wrist & Third-person & Wrist \\
\midrule
-- & Query & (51, 44, 56, 50) & (38, 50, 62, 83) & (66, 43, 89, 66) & (0, 0, 14, 3) \\
\midrule
\multirow{4}{*}{Image-based}
 & Top-1 & (49, 57, 55, 66) & (43, 16, 59, 43) & (67, 38, 90, 59) & (0, 46, 6, 82) \\
 & Top-2 & (53, 62, 60, 70) & (42, 3, 57, 32) & (69, 40, 91, 62) & (0, 35, 14, 82) \\
 & Top-3 & (49, 57, 55, 66) & (43, 12, 59, 40) & (67, 38, 90, 59) & (0, 43, 6, 82) \\
 & Top-4 & (49, 57, 55, 66) & (43, 20, 59, 47) & (67, 38, 90, 59) & (0, 50, 6, 82) \\
\midrule
\multirow{4}{*}{Box-aware}
 & Top-1 & (53, 47, 59, 53) & (36, 51, 57, 83) & (67, 43, 91, 66) & (0, 0, 9, 36) \\
 & Top-2 & (53, 47, 59, 53) & (36, 51, 58, 83) & (67, 43, 91, 66) & (0, 0, 6, 34) \\
 & Top-3 & (53, 47, 59, 53) & (34, 52, 59, 83) & (67, 43, 91, 66) & (0, 7, 2, 32) \\
 & Top-4 & (53, 45, 58, 51) & (32, 53, 65, 83) & (67, 43, 91, 66) & (0, 26, 1, 29) \\
\bottomrule
\end{tabular*}
\end{table}

\clearpage
\section{Additional Results}
\label{app:more}

\subsection{Paired comparisons and manipulation stages}

\Cref{tab:ablation} gives the paired comparisons behind the main results,
and \cref{tab:stages} all manipulation stages. With seven or eight objects
and 150 trials per target, RegICL succeeds 52 times with chocolate pudding, 34 with orange juice, 13
with bbq sauce, 9 with salad dressing, and 8 with ketchup.
\Cref{tab:steps} adds the policy without boxes to the comparison over
training steps.

\begin{table}[!htb]
\tablestyle
\caption{Paired comparisons with ground-truth boxes. Entries are numbers of trials in which only policy A or only policy B succeeds, with the McNemar $p$-value. $^\ddagger$300 trials.}
\label{tab:ablation}
\begin{tabular*}{\linewidth}{@{\extracolsep{\fill}}lcccccc@{}}
\toprule
 & \multicolumn{3}{c}{7--8 objects (750 trials)} & \multicolumn{3}{c}{4 objects (300 trials)} \\
\cmidrule(lr){2-4}\cmidrule(l){5-7}
Policy A vs.\ policy B & Only A & Only B & $p$ & Only A & Only B & $p$ \\
\midrule
\tabgroup{7}{RegICL against the baselines} \\
RegICL vs.\ image-only & 106 & 4 & $<$ .001 & 55 & 12 & $<$ .001 \\
RegICL vs.\ fine-tuning$^\ddagger$ & 35 & 7 & $<$ .001 & 35 & 29 & .53 \\
\midrule
\tabgroup{7}{Box-aware vs.\ image-based retrieval} \\
with no box & 32 & 9 & $<$ .001 & 30 & 8 & $<$ .001 \\
with text boxes & 62 & 62 & 1.0 & 38 & 25 & .13 \\
\midrule
\tabgroup{7}{Text boxes vs.\ no box} \\
with image-based retrieval & 112 & 10 & $<$ .001 & 42 & 12 & $<$ .001 \\
with box-aware retrieval & 102 & 23 & $<$ .001 & 44 & 23 & .014 \\
\bottomrule
\end{tabular*}
\end{table}

\begin{table}[!htb]
\tablestyle
\caption{Manipulation stages (\% of 300 trials) with ground-truth boxes. Distances are horizontal, and ``target lifted'' means that the target is the first object lifted. Lower is better for ``wrong object lifted first''.}
\label{tab:stages}
\begin{tabular*}{\linewidth}{@{\extracolsep{\fill}}llccccc@{}}
\toprule
Retrieval & Policy input & \makecell{Target\\contacted first} & \makecell{Within 3\,cm\\of target} & \makecell{Wrong object\\lifted first} & \makecell{Target\\lifted} & Success \\
\midrule
\tabgroup{7}{Seven or eight objects} \\
None (fine-tuning) & No box & 19.0 & 33.0 & 39.7 & 6.0 & 5.3 \\
Image-based & No box & 9.0 & 32.7 & 30.0 & 3.7 & 2.0 \\
Image-based & Box tokens & 13.0 & 34.0 & 26.3 & 3.7 & 2.7 \\
Image-based & Text boxes & 51.0 & 80.7 & \textbf{8.7} & 23.3 & 14.0 \\
Box-aware & No box & 16.0 & 37.3 & 32.3 & 6.7 & 4.0 \\
Box-aware & Text boxes (RegICL) & \textbf{58.3} & \textbf{83.3} & 9.0 & \textbf{28.7} & \textbf{14.7} \\
\midrule
\tabgroup{7}{Four objects} \\
None (fine-tuning) & No box & 45.3 & 59.0 & 24.3 & 29.3 & 22.3 \\
Image-based & No box & 29.3 & 42.0 & 34.7 & 17.7 & 10.0 \\
Image-based & Box tokens & 28.0 & 36.7 & 27.3 & 11.3 & 9.0 \\
Image-based & Text boxes & 74.3 & 74.3 & \textbf{8.7} & 30.7 & 20.0 \\
Box-aware & No box & 45.3 & 57.0 & 23.3 & 26.0 & 17.3 \\
Box-aware & Text boxes (RegICL) & \textbf{84.7} & \textbf{82.7} & 12.7 & \textbf{35.0} & \textbf{24.3} \\
\bottomrule
\end{tabular*}
\end{table}

\begin{table}[!htb]
\tablestyle
\caption{Success rate (\%) over training steps with seven or eight objects and ground-truth boxes (300 trials per entry).}
\label{tab:steps}
\begin{tabular*}{\linewidth}{@{\extracolsep{\fill}}llccc@{}}
\toprule
Policy input & Retrieval & 10k steps & 20k steps & 30k steps \\
\midrule
No box & Image-based & 0.7 & 2.0 & 2.0 \\
No box & Box-aware & 0.7 & 3.3 & 4.0 \\
\midrule
Text boxes & Image-based & 3.3 & 12.3 & 14.0 \\
Text boxes & Box-aware (RegICL) & \textbf{8.0} & \textbf{16.7} & \textbf{14.7} \\
\bottomrule
\end{tabular*}
\end{table}

\subsection{Detector boxes}
\label{app:detectors}

\begin{figure}[!htb]
\centering\footnotesize
\begin{tikzpicture}
\begin{axis}[scale only axis, height=45mm, width=80mm, xmin=0, xmax=100, ymin=0, ymax=60,
  xtick={0,25,...,100}, ytick={0,20,...,60}, xlabel={Target IoU of the detector (\%)},
  ylabel={Target contacted first (\%)}, ylabel shift=4pt, axis x line*=bottom, axis y line*=left,
  tick style={draw=none}, axis line style={ERLRule}, ymajorgrids, grid style={ERLRule!55},
  mark size=2.4pt, legend pos=outer north east, legend cell align=left,
  legend style={draw=none, font=\footnotesize}]
\addplot[only marks, mark=*, chartblue] coordinates {(65.4,39) (60.2,33) (67.5,37)};
\addplot[only marks, mark=triangle*, chartblue] coordinates {(19.5,15) (9.3,11) (3.6,16)};
\addplot[only marks, mark=square*, chartblue] coordinates {(91.8,46) (85.3,40) (91.1,53)};
\addplot[only marks, mark=*, chartorange] coordinates {(68.1,26) (59.0,14) (55.8,30)};
\addplot[only marks, mark=triangle*, chartorange] coordinates {(64.9,26) (60.7,25) (67.6,28)};
\addplot[only marks, mark=square*, chartorange] coordinates {(74.1,34) (70.7,20) (67.4,40)};
\legend{YOLO-World, YOLO-World (+ randomised), YOLO-World (+ LIBERO-Object)$^\dagger$, Qwen3-VL, Qwen3-VL (+ randomised), Qwen3-VL (+ LIBERO-Object)$^\dagger$}
\end{axis}
\end{tikzpicture}
\caption{\textbf{More accurate boxes guide the policy to the target more often.}
Each point is one detector in one variant with seven or eight objects (100
trials), for the text-box policy with image-based retrieval.
$^\dagger$Includes labels of the held-out objects.}
\label{fig:iou}
\end{figure}
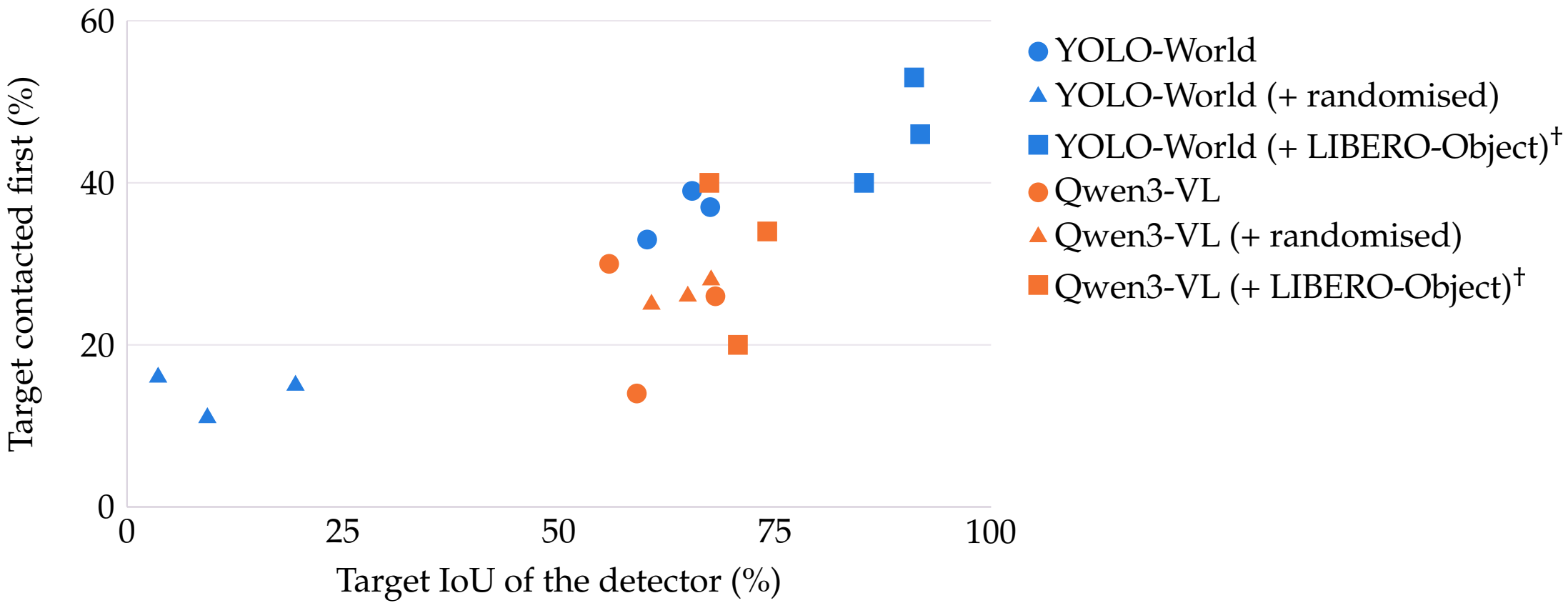

\Cref{tab:sources,tab:sources4} list all detectors, and \cref{fig:iou}
relates their accuracy to target selection. The IoU is measured on
50 separate frames per variant, with missed targets counted as zero.

During the rollouts with seven or eight objects, the boxes returned by
YOLO-World have a mean IoU over target and destination of 77--86\% in the
third-person view and 87--88\% in the wrist view. Qwen3-VL answers almost
every query, but reaches only 64--68\% and 40--52\%. The difference in
success between the two (9.3\% against 6.3\%) is not significant
($p = 0.12$).

Training on the randomised scenes reduces the IoU of YOLO-World to 20\% or
less. Adding the original LIBERO-Object scenes brings the success with both
detectors close to that with ground-truth boxes, but these scenes contain
labels of the held-out objects.

\begin{table}[!htb]
\tablestyle
\setlength{\tabcolsep}{3pt}
\caption{Effect of the query-box source with seven or eight objects, for the text-box policy with image-based retrieval. All values except $p$ are percentages. \emph{Target first} is the share of trials in which the target is contacted first. The $p$-values compare success with the no-box policy and with ground-truth (GT) boxes. A plus sign marks data added to LIBERO-90. $^\dagger$Includes labels of the held-out objects.}
\label{tab:sources}
\begin{tabular*}{\linewidth}{@{\extracolsep{\fill}}llcccccccccc@{}}
\toprule
 & & \multicolumn{3}{c}{Target IoU} & \multicolumn{4}{c}{Success rate} & \multirow{2}{*}[-0.4ex]{\makecell{Target\\first}} & \multicolumn{2}{c}{$p$-value vs.} \\
\cmidrule(lr){3-5}\cmidrule(lr){6-9}\cmidrule(l){11-12}
Query boxes & Training data & rand & dup & sim. & rand & dup & sim. & All & & No box & GT \\
\midrule
None (no-box policy) & -- & -- & -- & -- & 1.0 & 3.0 & 2.0 & 2.0 & 9.0 & -- & $<$ .001 \\
Ground truth & -- & -- & -- & -- & 11.0 & 12.0 & 19.0 & \textbf{14.0} & 51.0 & $<$ .001 & -- \\
\midrule
YOLO-World & LIBERO-90 & 65.4 & 60.2 & 67.5 & 8.0 & 9.0 & 11.0 & 9.3 & 36.3 & $<$ .001 & .020 \\
Qwen3-VL & LIBERO-90 & 68.1 & 59.0 & 55.8 & 6.0 & 4.0 & 9.0 & 6.3 & 23.3 & .011 & $<$ .001 \\
YOLO-World & + randomised & 19.5 & 9.3 & 3.6 & 3.0 & 4.0 & 5.0 & 4.0 & 14.0 & .18 & $<$ .001 \\
Qwen3-VL & + randomised & 64.9 & 60.7 & 67.6 & 7.0 & 7.0 & 9.0 & 7.7 & 26.3 & $<$ .001 & .002 \\
YOLO-World & + LIBERO-Object$^\dagger$ & 91.8 & 85.3 & 91.1 & 10.0 & 10.0 & 18.0 & 12.7 & 46.3 & $<$ .001 & .60 \\
Qwen3-VL & + LIBERO-Object$^\dagger$ & 74.1 & 70.7 & 67.4 & 9.0 & 11.0 & 15.0 & 11.7 & 31.3 & $<$ .001 & .34 \\
\midrule
Missing & -- & -- & -- & -- & 3.0 & 3.0 & 2.0 & 2.7 & 12.7 & .77 & $<$ .001 \\
Random & -- & -- & -- & -- & 3.0 & 0.0 & 1.0 & 1.3 & 10.7 & .75 & $<$ .001 \\
\bottomrule
\end{tabular*}
\end{table}

\begin{table}[!htb]
\tablestyle
\caption{Effect of the query-box source with four objects, for the text-box policy trained on four-object scenes. Columns are as in \cref{tab:sources}.}
\label{tab:sources4}
\begin{tabular*}{\linewidth}{@{\extracolsep{\fill}}llccccccc@{}}
\toprule
 & & \multicolumn{4}{c}{Success rate} & \multirow{2}{*}[-0.4ex]{\makecell{Target\\first}} & \multicolumn{2}{c}{$p$-value vs.} \\
\cmidrule(lr){3-6}\cmidrule(l){8-9}
Query boxes & Training data & rand & dup & sim. & All & & No box & GT \\
\midrule
None (no-box policy) & -- & 11.0 & 12.0 & 7.0 & 10.0 & 29.3 & -- & $<$ .001 \\
Ground truth & -- & 22.0 & 18.0 & 20.0 & 20.0 & 74.3 & $<$ .001 & -- \\
\midrule
YOLO-World & LIBERO-90 & 19.0 & 17.0 & 16.0 & 17.3 & 56.0 & .002 & .22 \\
Qwen3-VL & LIBERO-90 & 24.0 & 14.0 & 10.0 & 16.0 & 47.0 & .015 & .11 \\
YOLO-World & + randomised & 13.0 & 10.0 & 8.0 & 10.3 & 33.0 & 1.0 & $<$ .001 \\
Qwen3-VL & + randomised & 23.0 & 17.0 & 12.0 & 17.3 & 57.3 & .002 & .28 \\
YOLO-World & + LIBERO-Object$^\dagger$ & 25.0 & 20.0 & 16.0 & \textbf{20.3} & 69.3 & $<$ .001 & 1.0 \\
Qwen3-VL & + LIBERO-Object$^\dagger$ & 21.0 & 10.0 & 17.0 & 16.0 & 57.3 & .011 & .10 \\
\midrule
Missing & -- & 13.0 & 6.0 & 2.0 & 7.0 & 28.0 & .16 & $<$ .001 \\
Random & -- & 13.0 & 9.0 & 3.0 & 8.3 & 30.7 & .46 & $<$ .001 \\
\bottomrule
\end{tabular*}
\end{table}

\Cref{tab:retrieval} uses detector boxes to rank the demonstrations.
With YOLO-World boxes, RegICL still improves on the image-only baseline,
from 2.0\% to 11.0\% with seven or eight objects ($p < 0.001$) and from
10.0\% to 15.3\% with four ($p = 0.026$). Its success does not differ
significantly from that of image-based retrieval with the same boxes
(9.3\% and 17.3\%). With Qwen3-VL boxes, box-aware retrieval lowers the
success of the text-box policy with four objects from 16.0\% to 7.7\%
($p < 0.001$). Box-aware retrieval therefore needs accurate boxes.

\begin{table}[!htb]
\tablestyle
\caption{Success rate (\%) of box-aware retrieval with different query boxes. The text-box policy receives the same boxes as input.}
\label{tab:retrieval}
\begin{tabular*}{\linewidth}{@{\extracolsep{\fill}}llcccc@{}}
\toprule
Scenes & Policy input & Trials & Ground truth & YOLO-World & Qwen3-VL \\
\midrule
LIBERO-90 & No box & 200 & \textbf{29.5} & 26.5 & -- \\
\midrule
7--8 objects & No box & 300 & \textbf{4.0} & 2.3 & 0.3 \\
 & Text boxes (RegICL) & 300 & \textbf{14.7} & 11.0 & 5.3 \\
\midrule
4 objects & No box & 300 & \textbf{17.3} & 16.0 & 12.0 \\
 & Text boxes (RegICL) & 300 & \textbf{24.3} & 15.3 & 7.7 \\
\bottomrule
\end{tabular*}
\end{table}

\subsection{Object counts and fixed layouts}

\Cref{tab:clutter} varies the number of objects between training and test.
\Cref{tab:fixed} covers the
original benchmarks.

\begin{table}[!htb]
\tablestyle
\caption{Success rate (\%) when the number of objects differs between training and test, with image-based retrieval and ground-truth boxes. Each variant has 100 trials.}
\label{tab:clutter}
\begin{tabular*}{\linewidth}{@{\extracolsep{\fill}}lcccc@{}}
\toprule
Policy input & rand & dup & similar & All \\
\midrule
\tabgroup{5}{Trained and tested with seven or eight objects} \\
No box & 1.0 & 3.0 & 2.0 & 2.0 \ci{0.9, 4.3} \\
Box tokens & 2.0 & 4.0 & 2.0 & 2.7 \ci{1.4, 5.2} \\
Text boxes & 11.0 & 12.0 & 19.0 & \textbf{14.0} \ci{10.5, 18.4} \\
\midrule
\tabgroup{5}{Trained with seven or eight objects, tested with four} \\
No box & 2.0 & 1.0 & 5.0 & 2.7 \ci{1.4, 5.2} \\
Box tokens & 3.0 & 1.0 & 4.0 & 2.7 \ci{1.4, 5.2} \\
Text boxes & 23.0 & 20.0 & 20.0 & \textbf{21.0} \ci{16.8, 26.0} \\
\midrule
\tabgroup{5}{Trained and tested with four objects} \\
No box & 11.0 & 12.0 & 7.0 & 10.0 \ci{7.1, 13.9} \\
Box tokens & 14.0 & 9.0 & 4.0 & 9.0 \ci{6.3, 12.8} \\
Text boxes & 22.0 & 18.0 & 20.0 & \textbf{20.0} \ci{15.9, 24.9} \\
\bottomrule
\end{tabular*}
\end{table}

\begin{table}[!htb]
\tablestyle
\caption{Success rate (\%) in fixed layouts with image-based retrieval. Missing and random boxes apply to all blocks, YOLO-World boxes only to the query.}
\label{tab:fixed}
\begin{tabular*}{\linewidth}{@{\extracolsep{\fill}}lccccc@{}}
\toprule
 & & \multicolumn{4}{c}{Boxes given to the policy} \\
\cmidrule(l){3-6}
Policy input & No boxes & Missing & Ground truth & YOLO-World & Random \\
\midrule
\tabgroup{6}{LIBERO-90 (30k training steps, 200 trials per entry)} \\
No box & \textbf{27.5} & -- & -- & -- & -- \\
Box tokens & -- & 25.5 & 26.5 & 27.0 & 26.0 \\
Text boxes & -- & 12.5 & 15.5 & 16.0 & 13.5 \\
\midrule
\tabgroup{6}{LIBERO-Object (10k training steps, 250 trials per entry)} \\
No box & \textbf{62.8} & -- & -- & -- & -- \\
Box tokens & -- & 60.4 & 59.6 & 56.4 & 60.8 \\
Text boxes & -- & 42.0 & 55.2 & 49.6 & 45.6 \\
\bottomrule
\end{tabular*}
\end{table}

\end{document}

%% file: preamble.tex
\usepackage{mathtools}
\usepackage{booktabs}
\usepackage{graphicx}
\usepackage{subcaption}
\usepackage{multirow}
\usepackage{float}
\usepackage{xcolor}
\usepackage{url}
\usepackage[nameinlink,capitalise]{cleveref}

\usepackage{makecell}

\usepackage{placeins}
\newcommand{\tablestyle}{\centering\footnotesize\renewcommand{\arraystretch}{1.08}\setlength{\tabcolsep}{4pt}}
\newcommand{\tabgroup}[2]{\multicolumn{#1}{@{}l}{\itshape #2}}
\newcommand{\ci}[1]{{\scriptsize[#1]}}

\usepackage{pgfplots}
\usepackage{pgfplotstable}
\pgfplotsset{compat=1.17}
\definecolor{chartblue}{HTML}{257DE0}
\definecolor{chartorange}{HTML}{F47230}

%% file: distance_data.tex
\pgfplotstableread{
cm finetune image boxretrieval text regicl
0.0 0.00 0.00 0.00 0.00 0.00
0.1 1.67 0.00 0.67 5.33 5.67
0.2 3.33 0.67 3.00 10.33 9.67
0.3 5.00 2.00 5.67 15.00 14.67
0.4 6.33 4.00 6.67 21.00 21.33
0.5 9.00 5.67 9.33 26.33 28.33
0.6 10.00 8.00 12.00 31.67 32.67
0.7 12.33 10.33 15.00 36.00 37.00
0.8 14.00 12.33 16.00 41.00 40.33
0.9 15.00 14.33 17.00 43.67 44.00
1.0 16.67 15.33 17.33 46.33 48.33
1.1 18.33 16.67 18.67 48.33 53.67
1.2 19.33 17.00 20.33 51.00 55.33
1.3 19.67 18.67 21.00 53.00 58.33
1.4 20.00 19.67 22.33 54.33 60.00
1.5 21.33 20.00 23.67 57.67 62.33
1.6 22.00 20.67 25.00 58.67 64.00
1.7 23.00 21.67 25.67 61.00 66.00
1.8 24.67 22.67 27.00 63.33 69.00
1.9 25.67 23.00 27.67 64.67 71.00
2.0 26.00 23.33 28.33 66.00 73.33
2.1 27.67 24.33 29.67 67.33 74.00
2.2 28.67 25.00 30.67 69.00 75.67
2.3 28.67 27.00 32.00 69.33 76.67
2.4 29.67 28.33 33.33 72.00 77.33
2.5 29.67 29.67 34.33 72.67 78.67
2.6 30.33 30.67 35.67 74.33 79.67
2.7 31.33 31.00 36.67 75.67 80.33
2.8 32.00 31.00 37.00 77.00 81.00
2.9 32.67 32.33 37.33 78.67 82.00
3.0 33.00 33.00 37.33 81.00 83.33
3.1 34.00 33.67 37.33 81.67 84.67
3.2 34.33 34.00 37.33 82.33 85.33
3.3 34.33 34.00 38.00 82.67 85.33
3.4 35.00 35.00 38.67 83.00 86.00
3.5 35.67 35.33 39.33 83.33 86.33
3.6 36.00 36.33 39.67 84.33 87.00
3.7 36.67 36.67 41.33 85.33 87.67
3.8 38.33 37.67 43.00 86.00 88.33
3.9 40.33 38.33 43.33 86.67 89.67
4.0 41.67 39.33 44.33 87.67 90.67
4.1 42.67 41.67 45.33 87.67 91.00
4.2 42.67 42.00 45.67 88.00 91.00
4.3 43.33 43.33 47.00 88.00 91.67
4.4 43.33 44.00 47.33 88.00 92.33
4.5 44.33 44.00 47.33 88.33 92.33
4.6 44.67 44.33 47.67 88.67 92.67
4.7 45.33 45.33 49.33 89.67 93.00
4.8 46.00 46.00 49.33 90.33 93.33
4.9 46.00 46.67 49.33 90.67 93.33
5.0 47.00 47.33 49.33 91.00 93.33
5.1 47.33 47.33 50.00 91.00 93.67
5.2 47.33 48.67 50.67 91.33 94.00
5.3 48.00 49.00 52.67 92.33 94.33
5.4 48.33 49.67 52.67 92.67 94.67
5.5 49.00 51.00 54.00 92.67 95.00
5.6 50.00 51.00 54.33 93.00 95.00
5.7 51.33 51.00 54.67 94.33 95.33
5.8 51.33 52.33 55.33 94.33 96.33
5.9 51.33 53.00 56.33 94.33 96.33
6.0 51.33 53.33 57.33 94.67 96.33
6.1 52.33 53.67 57.67 94.67 96.67
6.2 53.67 55.00 58.33 94.67 96.67
6.3 53.67 55.33 58.67 95.00 96.67
6.4 54.00 55.33 59.00 95.00 96.67
6.5 54.33 56.67 59.33 95.00 97.00
6.6 54.67 57.67 60.00 95.33 97.00
6.7 55.33 58.00 61.67 95.67 97.00
6.8 56.00 58.00 62.67 95.67 97.00
6.9 56.33 58.33 62.67 95.67 97.00
7.0 56.67 59.33 64.00 95.67 97.33
7.1 57.00 60.33 64.00 95.67 97.67
7.2 58.00 61.00 65.33 95.67 97.67
7.3 59.00 62.00 66.00 96.00 97.67
7.4 60.67 63.00 66.33 96.00 98.00
7.5 60.67 63.67 67.00 97.00 98.00
7.6 61.67 64.33 67.33 97.00 98.00
7.7 62.33 65.00 68.00 97.00 98.00
7.8 63.00 65.33 68.67 97.00 98.00
7.9 63.00 66.33 69.00 97.00 98.00
8.0 63.67 66.33 70.00 97.00 98.00
8.1 64.00 66.67 70.67 97.00 98.33
8.2 65.33 67.67 71.33 97.00 98.33
8.3 66.67 67.67 72.00 97.00 98.33
8.4 67.00 68.00 72.67 97.33 98.33
8.5 68.67 69.00 73.67 97.67 98.33
8.6 69.33 69.00 73.67 98.00 98.67
8.7 69.33 70.00 74.00 98.00 98.67
8.8 69.33 70.33 74.33 98.33 98.67
8.9 69.67 70.67 74.67 98.33 98.67
9.0 70.00 71.33 75.00 98.33 98.67
9.1 70.67 71.67 75.67 98.33 98.67
9.2 71.00 73.00 76.33 98.33 98.67
9.3 73.33 73.33 76.67 98.67 99.00
9.4 73.67 74.00 77.33 98.67 99.33
9.5 73.67 74.33 78.33 98.67 99.33
9.6 74.00 75.67 79.67 99.00 99.33
9.7 74.33 77.00 80.33 99.00 99.33
9.8 75.00 77.67 80.67 99.00 99.33
9.9 75.33 78.67 81.00 99.00 99.33
10.0 76.00 79.00 81.00 99.00 99.33
10.1 76.00 79.33 81.33 99.00 99.33
10.2 76.33 80.67 82.33 99.00 99.33
10.3 77.00 80.67 82.67 99.00 99.33
10.4 77.00 80.67 82.67 99.00 99.33
10.5 78.00 81.00 83.00 99.00 99.33
10.6 78.00 81.00 83.00 99.00 99.33
10.7 78.00 81.00 83.33 99.00 99.33
10.8 78.67 81.67 83.67 99.00 99.67
10.9 79.33 81.67 83.67 99.00 99.67
11.0 80.33 82.33 84.33 99.00 99.67
11.1 80.33 82.67 84.67 99.00 99.67
11.2 81.33 84.00 85.33 99.00 99.67
11.3 81.33 84.00 85.33 99.00 99.67
11.4 81.67 84.33 85.67 99.00 99.67
11.5 81.67 84.67 85.67 99.00 99.67
11.6 81.67 85.00 85.67 99.00 99.67
11.7 81.67 85.00 86.00 99.00 99.67
11.8 82.33 85.67 86.33 99.00 99.67
11.9 82.33 85.67 86.33 99.00 99.67
12.0 82.67 85.67 86.67 99.00 99.67
12.1 82.67 86.00 87.00 99.00 99.67
12.2 82.67 86.00 87.00 99.00 99.67
12.3 83.00 86.33 87.33 99.00 99.67
12.4 83.67 86.67 87.67 99.00 99.67
12.5 84.67 87.00 88.00 99.00 99.67
12.6 85.00 87.00 88.00 99.00 99.67
12.7 85.00 87.00 88.67 99.00 99.67
12.8 85.00 87.33 88.67 99.00 99.67
12.9 85.00 88.67 89.00 99.00 99.67
13.0 85.67 89.00 90.33 99.00 99.67
13.1 85.67 90.00 90.33 99.00 99.67
13.2 86.33 90.00 90.33 99.00 99.67
13.3 86.67 90.33 90.67 99.00 99.67
13.4 87.33 91.00 91.33 99.00 99.67
13.5 88.00 91.33 91.67 99.00 99.67
13.6 88.33 91.67 91.67 99.00 99.67
13.7 88.33 91.67 91.67 99.33 99.67
13.8 89.00 91.67 92.00 99.33 99.67
13.9 89.00 92.00 92.00 99.33 99.67
14.0 89.00 92.33 92.00 99.33 99.67
14.1 89.33 92.67 92.00 99.33 99.67
14.2 89.33 92.67 92.00 99.33 99.67
14.3 90.00 92.67 92.33 99.33 99.67
14.4 90.00 92.67 92.67 99.33 99.67
14.5 90.00 92.67 93.00 99.33 99.67
14.6 90.00 93.00 93.33 99.33 99.67
14.7 90.00 93.67 93.33 99.33 99.67
14.8 90.67 94.00 93.67 99.33 99.67
14.9 91.00 94.67 94.00 99.33 99.67
15.0 91.00 94.67 94.00 99.33 99.67
}\distanceseven
\pgfplotstableread{
cm finetune image boxretrieval text regicl
0.0 0.33 0.00 0.33 0.00 0.00
0.1 4.67 3.33 4.33 5.67 8.67
0.2 11.67 6.33 10.00 14.00 18.33
0.3 18.33 8.67 12.33 21.00 27.00
0.4 23.33 10.67 15.67 25.00 32.33
0.5 27.33 14.33 19.67 30.00 38.33
0.6 30.33 17.00 24.00 34.33 42.33
0.7 33.33 21.00 27.67 39.67 46.33
0.8 37.33 24.00 31.33 43.00 50.67
0.9 39.00 25.67 33.67 45.67 52.67
1.0 40.00 26.33 36.67 48.33 56.67
1.1 41.00 28.33 39.00 50.33 60.33
1.2 43.00 30.00 40.33 51.67 62.00
1.3 43.67 31.33 43.33 54.00 64.00
1.4 46.00 32.00 45.33 56.00 64.67
1.5 48.00 32.33 46.67 58.67 67.67
1.6 48.67 33.33 47.00 60.33 69.67
1.7 49.67 33.33 48.33 61.33 72.33
1.8 51.33 33.33 48.67 64.67 74.67
1.9 51.33 35.00 49.67 66.67 76.00
2.0 52.00 36.33 50.67 67.67 76.67
2.1 54.33 36.67 52.00 69.00 77.33
2.2 55.00 36.67 52.33 69.67 77.33
2.3 56.00 37.33 53.67 70.67 77.67
2.4 56.67 37.67 54.00 71.00 78.67
2.5 57.00 38.67 55.33 71.00 79.67
2.6 58.00 41.00 56.33 71.67 80.33
2.7 58.00 41.00 56.67 72.67 81.33
2.8 58.33 41.00 56.67 73.00 81.67
2.9 58.67 41.33 57.00 74.00 82.00
3.0 59.00 42.00 57.00 74.33 82.67
3.1 60.00 42.33 57.67 75.33 82.67
3.2 60.67 43.00 57.67 75.67 83.33
3.3 61.00 43.33 58.00 76.00 83.33
3.4 61.33 44.00 58.67 76.33 83.67
3.5 61.33 45.00 59.33 76.67 84.00
3.6 61.67 46.67 60.67 77.67 84.00
3.7 62.00 47.33 61.00 78.33 84.67
3.8 62.67 47.33 61.00 78.33 84.67
3.9 63.33 48.00 61.33 78.33 85.33
4.0 64.33 48.33 62.33 78.67 86.00
4.1 64.67 49.33 62.67 79.00 86.33
4.2 65.00 50.00 63.33 79.33 87.33
4.3 66.00 51.33 64.33 80.33 87.33
4.4 66.33 51.33 64.67 81.33 87.33
4.5 66.67 51.67 65.00 81.67 88.00
4.6 67.33 52.00 65.67 82.33 89.00
4.7 67.67 53.00 66.33 82.67 89.67
4.8 67.67 53.00 66.67 83.00 90.00
4.9 67.67 53.33 67.33 83.67 90.00
5.0 67.67 54.00 67.33 83.67 90.33
5.1 67.67 55.33 68.00 84.33 90.67
5.2 68.67 56.33 68.33 85.00 91.67
5.3 69.00 57.00 68.67 86.00 91.67
5.4 69.33 58.00 69.00 86.67 92.33
5.5 70.33 58.67 70.00 87.00 92.33
5.6 71.67 59.33 70.33 87.00 93.00
5.7 72.00 59.67 70.33 87.00 93.00
5.8 72.00 59.67 70.67 87.33 93.67
5.9 72.33 59.67 70.67 88.00 94.33
6.0 72.33 60.00 71.00 88.33 94.33
6.1 72.33 60.33 71.67 88.33 94.33
6.2 73.00 61.00 72.33 88.33 94.33
6.3 73.00 61.33 72.33 88.33 94.67
6.4 73.33 61.33 72.67 88.33 94.67
6.5 73.33 61.67 73.00 88.33 95.33
6.6 74.00 61.67 73.00 89.00 95.67
6.7 74.67 62.33 74.33 89.67 96.67
6.8 74.67 62.67 75.00 89.67 97.00
6.9 74.67 63.00 75.00 90.00 97.00
7.0 75.00 63.67 76.33 90.00 97.00
7.1 76.00 64.67 77.33 90.33 97.00
7.2 76.33 64.67 77.33 90.33 97.00
7.3 77.00 65.67 78.33 90.33 97.00
7.4 77.33 66.00 79.00 90.33 97.00
7.5 78.67 66.67 79.33 91.00 97.00
7.6 78.67 67.33 79.67 91.33 97.00
7.7 79.00 67.67 79.67 91.33 97.33
7.8 79.33 69.33 79.67 92.00 97.67
7.9 79.33 69.67 80.33 92.33 97.67
8.0 79.67 70.00 80.67 92.33 97.67
8.1 79.67 70.33 80.67 92.67 98.33
8.2 80.00 70.33 81.33 92.67 98.33
8.3 80.00 71.67 82.00 92.67 98.33
8.4 80.33 72.67 83.00 93.00 98.67
8.5 80.67 72.67 83.00 93.00 98.67
8.6 81.00 72.67 83.33 93.00 99.00
8.7 81.00 73.33 83.67 93.33 99.33
8.8 81.00 73.33 84.33 94.00 99.33
8.9 81.67 74.67 84.67 94.00 99.33
9.0 81.67 74.67 84.67 94.67 99.33
9.1 82.33 74.67 85.00 95.00 99.33
9.2 83.00 75.00 85.33 95.00 99.33
9.3 83.00 75.33 86.00 95.00 99.33
9.4 83.00 75.67 86.00 95.00 100.00
9.5 83.00 76.00 86.00 95.00 100.00
9.6 83.33 76.00 86.00 95.00 100.00
9.7 83.67 76.67 86.33 95.33 100.00
9.8 83.67 77.00 87.67 95.33 100.00
9.9 83.67 77.33 88.00 95.67 100.00
10.0 84.00 78.00 88.00 95.67 100.00
10.1 84.33 78.67 88.00 96.00 100.00
10.2 85.00 79.33 88.33 96.00 100.00
10.3 85.00 79.67 89.00 96.00 100.00
10.4 85.33 80.33 90.00 96.33 100.00
10.5 86.00 80.33 90.33 96.33 100.00
10.6 86.00 80.33 90.33 96.33 100.00
10.7 86.33 80.33 90.33 96.67 100.00
10.8 87.00 80.33 90.33 96.67 100.00
10.9 87.33 80.33 90.33 96.67 100.00
11.0 88.00 81.00 90.33 96.67 100.00
11.1 88.00 81.33 91.00 97.00 100.00
11.2 88.00 81.67 91.00 97.00 100.00
11.3 88.00 82.00 91.00 97.00 100.00
11.4 88.33 82.33 91.00 97.00 100.00
11.5 88.67 82.67 91.00 97.00 100.00
11.6 88.67 82.67 91.33 97.00 100.00
11.7 89.33 82.67 92.00 97.00 100.00
11.8 89.33 83.00 92.33 97.00 100.00
11.9 89.33 83.00 92.33 97.00 100.00
12.0 89.33 83.00 92.33 97.00 100.00
12.1 89.33 83.67 92.33 97.33 100.00
12.2 89.33 83.67 92.33 97.33 100.00
12.3 89.33 84.33 92.33 97.33 100.00
12.4 89.67 84.67 92.67 97.33 100.00
12.5 89.67 85.67 92.67 97.33 100.00
12.6 89.67 86.33 93.00 97.33 100.00
12.7 90.00 86.33 93.00 97.33 100.00
12.8 90.00 86.33 93.00 97.33 100.00
12.9 90.00 86.67 93.33 97.33 100.00
13.0 90.67 87.00 93.67 97.67 100.00
13.1 90.67 87.33 93.67 97.67 100.00
13.2 90.67 87.33 93.67 97.67 100.00
13.3 91.00 88.00 94.00 98.00 100.00
13.4 91.00 88.00 94.33 98.00 100.00
13.5 91.00 88.33 94.67 98.33 100.00
13.6 91.00 88.33 94.67 98.33 100.00
13.7 91.33 88.33 94.67 98.33 100.00
13.8 91.33 88.33 94.67 98.33 100.00
13.9 91.33 88.67 94.67 98.33 100.00
14.0 91.33 89.00 95.00 98.33 100.00
14.1 91.33 89.00 95.00 98.33 100.00
14.2 91.33 89.33 95.00 98.33 100.00
14.3 91.33 89.33 95.00 98.33 100.00
14.4 91.33 89.33 95.00 98.33 100.00
14.5 91.33 89.33 95.00 98.33 100.00
14.6 91.67 89.33 95.67 98.33 100.00
14.7 92.00 89.67 95.67 98.33 100.00
14.8 92.33 90.33 95.67 98.33 100.00
14.9 92.33 90.33 96.00 98.33 100.00
15.0 92.33 90.67 96.33 98.33 100.00
}\distancefour